\documentclass[letterpaper]{article}
\usepackage[preprint]{aaai2027}
\usepackage[hyphens]{url}
\usepackage{graphicx}
\usepackage{natbib}
\usepackage{caption}
\usepackage{booktabs}
\usepackage{array}
\usepackage{amsmath}
\usepackage{amssymb}
\usepackage{tikz}
\usetikzlibrary{arrows.meta,positioning}

\title{CLASP: Lightly Annotated Support Collages for Insulator Segmentation}
\author{
    Hughes Perreault\textsuperscript{\rm 1},
    Guillaume Houle\textsuperscript{\rm 1},
    Mohamed Gaha\textsuperscript{\rm 1},
    Philippe Massicotte\textsuperscript{\rm 1},
    Christian Buteau\textsuperscript{\rm 1}
}
\affiliations{
    \textsuperscript{\rm 1}Hydro-Quebec, Montreal, Canada\\
    \{perreault.hughes, houle.guillaume2, gaha.mohamed, massicotte.philippe, buteau.christian\}@hydroquebec.com
}

\begin{document}
\maketitle
\suppressfloats[t]

\begin{abstract} Power utility inspection campaigns generate large volumes of imagery, placing a substantial workload on experts responsible for defect assessment and maintenance prioritization. This motivates AI-assisted inspection methods that can support defect recognition while reducing the need for costly task-specific annotations. This paper introduces CLASP (Collage-based Lightly Annotated Support Prompting), a sparse-support segmentation approach that arranges a few annotated support images and an unlabeled query on a shared canvas to guide a frozen SAM~3 model through support boxes, rendered point cues, and text. CLASP requires neither task-specific support pixel masks nor segmentation fine-tuning. On 252 public query images, CLASP improves mean foreground IoU from 0.351 with query-only prompting to 0.859, including empty predictions. The resulting masks are further evaluated for downstream utility inspection tasks. For unsupervised grouping of single- and double-shed pin insulators, CLASP improves the adjusted Rand index over the no-collage pathway. For three-class defect-severity classification on internal images, CLASP also improves macro-F1 and major-defect recall over the no-collage pathway. These results demonstrate that reusable sparse-support prompting can substantially improve foreground isolation while producing representations useful for object-type grouping and defect-severity assessment, without task-specific segmentation training. \end{abstract}

\section{Introduction}

Power utilities conduct regular inspections to assess the condition of distribution line assets and identify defects requiring corrective maintenance. These inspection campaigns generate large volumes of images, placing substantial demands on the diagnostic experts responsible for assessing anomalies and determining maintenance priorities. Misclassified anomalies can contribute to outages, increase maintenance costs, and compromise safety. In traditional inspection workflows, experts manually review detected anomalies, record them in an AMS (Asset Management System) and assign priorities for subsequent maintenance planning. However, the large volume of inspection imagery, combined with the prevalence of low-priority anomalies, creates a bottleneck that limits expert capacity and reduces the overall efficiency of the inspection process.

\begin{figure}[t]
\centering
\includegraphics[width=\columnwidth]{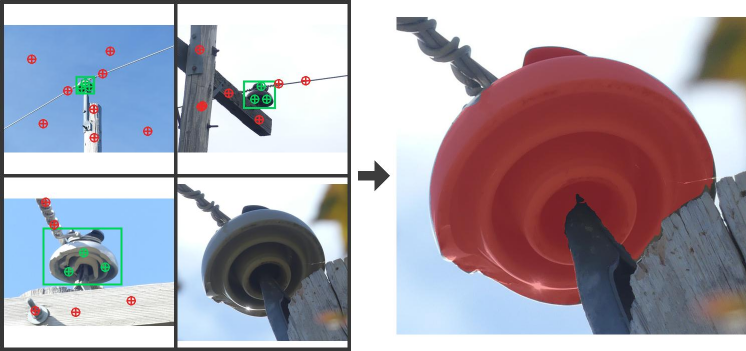}
\caption{Visual prompting without task-specific pixel-mask annotations. \textbf{Left:} Three support tiles, annotated with box prompts and rendered point cues, form a collage with an unlabeled query (bottom-right). \textbf{Right:} Frozen SAM~3 isolates the query insulator (red mask), without segmentation fine-tuning.}
\label{fig:teaser}
\end{figure}

These operational challenges motivate the development of AI-assisted inspection tools that support expert assessment while preserving access to visual evidence. This study introduces CLASP (Collage-based Lightly Annotated Support Prompting), a sparsely prompted segmentation method for utility inspection imagery, and investigates its application to object-type grouping and defect recognition. The proposed approach uses support box prompts and rendered point cues, together with text, to guide segmentation. It aims to support inspection workflows while retaining expert oversight.

CLASP implements this strategy through visual prompting. A few support images with support boxes and rendered point cues are tiled together with an unlabeled query in a collage that prompts SAM~3 to segment the query by analogy, without requiring task-specific support pixel masks. The same support bank is reused across multiple queries, so that fifteen annotated supports serve all 1,131 unique internal queries, and the segmentation model remains frozen. The evaluation first measures foreground isolation performance on a public dataset and then examines whether the resulting masks produce useful representations for downstream inspection tasks. For object-type clustering, the study compares original images, detector crops, SAM~3 without collage, and CLASP on single- and double-shed pin insulators. A supervised three-class severity grading task on an internal dataset provides a complementary evaluation. Both downstream tasks use the same segmentation component, rather than separate segmentation models developed for each task.

Our contributions are:
\begin{enumerate}
\item A reusable collage-prompting strategy that combines sparse support boxes and rendered point cues with a frozen SAM~3 model, requiring neither task-specific pixel-mask annotations nor segmentation fine-tuning (Figure~\ref{fig:teaser}).
\item A controlled paired evaluation on public data, in which only the support panels differ, demonstrating a mean foreground IoU of 0.859 compared with 0.351 for query-only prompting across all 252 queries, complemented by instance-level metrics and qualitative analysis.
\item A four-representation comparison demonstrating improved unsupervised grouping of single- and double-shed insulators, complemented by a 4.1-point macro-F1 improvement for internal three-class severity grading over the no-collage pathway.
\end{enumerate}

\section{Related Work}

\paragraph{Promptable Segmentation.}
Promptable segmentation models take an image together with a spatial or textual prompt and produce the corresponding segmentation mask. This paradigm was popularized by the Segment Anything (SAM) family and extended to video and open-vocabulary concepts in subsequent iterations~\citep{kirillov2023sam,ravi2024sam2,carion2025sam3}. A parallel line of research performs segmentation through visual in-context learning, in which the model imitates one or more support examples. In these approaches, the support signal typically consists of a pixel-level mask rendered onto a shared canvas~\citep{wang2023seggpt,wang2023painter}. SAM~3 also accepts exemplar boxes, but only within the image being segmented. In contrast, CLASP uses support boxes and text while rendering point markers directly into the support tiles, thereby eliminating the need for task-specific pixel-level support masks.

\paragraph{Few-Shot Segmentation.}
Few-shot segmentation adapts a segmentation model to a new object class using a handful of annotated support examples. Training-free approaches such as PerSAM and Matcher personalize SAM by matching features between support and query images, but they depend on pixel-level support masks~\citep{zhang2023persam,liu2024matcher}. Episodic methods meta-train a dedicated segmentation network on a large base set of classes with pixel-level mask annotations~\citep{min2021hypercorrelation,hong2022cost}. CLASP, in contrast, uses support boxes and rendered point cues with a frozen segmentation network, supplemented by a query-box detector as a fallback for utility images. The closest work is the concurrent study by \citet{tsai2026fsssam3}, which also pairs SAM~3 with a shared support-query canvas. However, their box prompts are derived from pixel-level support masks. Our utility inspection workflow instead relies on directly annotated support boxes and rendered point cues, and connects the instance-segmentation evaluation with a downstream defect-severity classification task (Table~\ref{tab:related}).

\begin{table}[t]
\centering
\small
\setlength{\tabcolsep}{2.5pt}
\begin{tabular}{@{}lllcc@{}}
\toprule
Method & Segmenter & Support & Canvas & Insp. \\
\midrule
SegGPT/Painter & In-context & Mask & \checkmark & -- \\
HSNet/VAT & Meta-trained & Mask & -- & -- \\
PerSAM/Matcher & Frozen SAM & Mask & -- & -- \\
FSS-SAM3 & Frozen SAM~3 & Mask & \checkmark & -- \\
CLASP & Frozen SAM~3 & Box+points & \checkmark & \checkmark \\
\bottomrule
\end{tabular}
\caption{Positioning against support-based segmentation methods~\citep{wang2023seggpt,wang2023painter,min2021hypercorrelation,hong2022cost,zhang2023persam,liu2024matcher,tsai2026fsssam3}. Only supports are annotated. Mask: pixel-level support masks, from which any support boxes are derived. Box+points: directly annotated boxes with rendered point cues. CLASP reuses one fixed bank for all queries (15 internal, 3 public). Insp.: evaluation on downstream inspection tasks.}
\label{tab:related}
\end{table}

\paragraph{Self-Supervised Embeddings for Defect Classification.}
Self-supervised Vision Transformers (ViTs) produce transferable image features without task labels, and frozen DINOv2/DINOv3 features can be used as off-the-shelf backbones across a range of visual tasks~\citep{dosovitskiy2021vit,oquab2024dinov2,darcet2024registers,simeoni2025dinov3}. We use the global classification (\texttt{CLS}) token for severity classification and type clustering. This keeps segmentation adaptation separate from representation learning while allowing the same frozen encoder to feed either a supervised classification head or an unsupervised grouping analysis.

\paragraph{Insulator Defect Detection.}
Prior work on insulator inspection covers detection, localization, and defect recognition using CNN detectors and transformer-based localizers~\citep{tao2018detection,cheng2022insulatordetr,weng2024insulatoryolo,jing2025focusnet}. In contrast, CLASP introduces sparse-support prompting with SAM~3 for insulator inspection and uses the resulting masks to extract frozen foundation-model representations for multi-class defect-severity classification of porcelain insulators.

\section{Method}

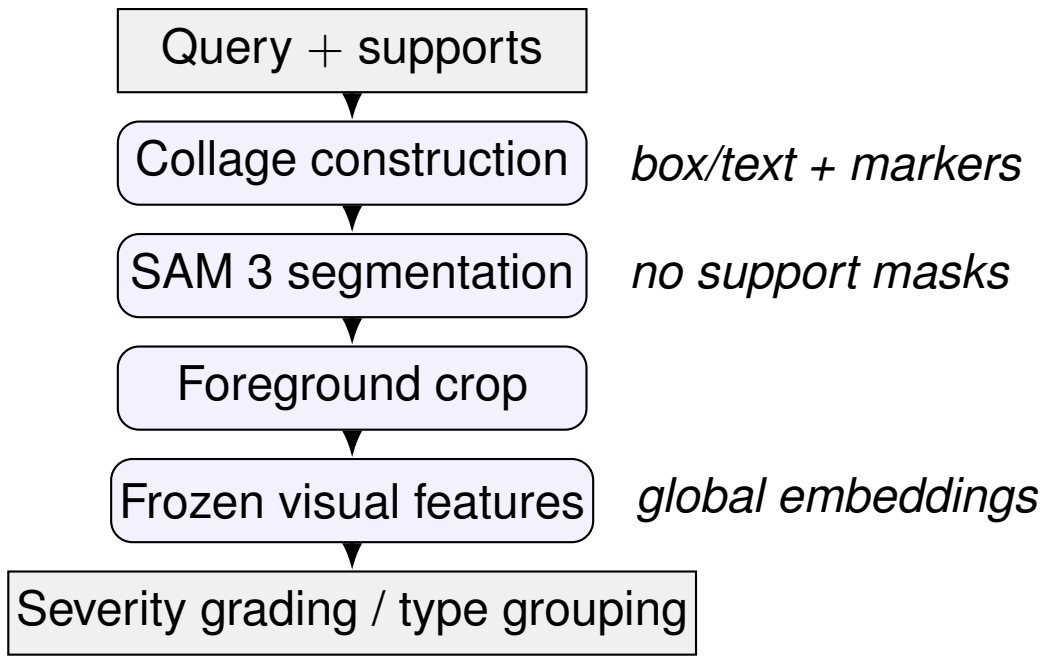
\begin{figure}[t]
\centering
\begin{tikzpicture}[
  font=\sffamily\small,
  box/.style={draw, rounded corners, align=center, minimum height=0.55cm,
              minimum width=3.1cm, inner sep=1.5pt, fill=blue!5},
  io/.style={draw, align=center, minimum height=0.55cm,
             minimum width=3.1cm, inner sep=1.5pt, fill=gray!12},
  arr/.style={-{Latex[length=1.8mm]}, thick},
  lbl/.style={font=\sffamily\small\itshape},
  node distance=1.8mm,
]
\node[io] (q) {Query $+$ supports};
\node[box, below=of q] (collage) {Collage construction};
\node[box, below=of collage] (sam) {SAM~3 segmentation};
\node[box, below=of sam] (emb) {Foreground crop};
\node[box, below=of emb] (svm) {Frozen visual features};
\node[io, below=of svm] (out) {Severity grading / type grouping};
\draw[arr] (q) -- (collage);
\draw[arr] (collage) -- (sam);
\draw[arr] (sam) -- (emb);
\draw[arr] (emb) -- (svm);
\draw[arr] (svm) -- (out);
\node[lbl, right=1.5mm of collage] {box/text + markers};
\node[lbl, right=1.5mm of sam] {no support masks};
\node[lbl, right=1.5mm of svm] {global embeddings};
\end{tikzpicture}
\caption{A common segmentation component for two inspection tasks. Support images and the query are tiled on a shared canvas that prompts frozen SAM~3. The foreground crop feeds a severity SVM or type clustering. Severity labels train only the SVM, while clustering uses no type labels.}
\label{fig:pipeline}
\end{figure}

The pipeline in Figure~\ref{fig:pipeline} first produces query masks using support images annotated with boxes and point cues. The resulting foreground crops are then used to extract frozen visual representations for either supervised severity grading or unsupervised type clustering. Importantly, the segmentation step is independent of downstream task labels.

\subsection{Collage Construction as Visual Prompt}

We use a collage-based in-context prompting strategy. We randomly selected fifteen utility support images and annotated each with a bounding box, positive and negative keypoints, and a brief generic text description of the target insulator. The same text description is used for all support and query images. Annotating a support takes about twenty seconds (informal estimate), so the whole bank costs a few minutes once. It is then reused unchanged for every query, and queries are never annotated. For each utility target image, we generate fifteen collages from the fixed support bank. Each collage combines the query with up to three support images on a $1600\times1600$ canvas divided into four panels, with the query placed in the bottom-right panel. The public benchmark uses a separate fixed set of three support images.

\subsection{Prompted Segmentation with SAM~3}

For each previously generated collage, we run SAM~3 with the text prompt and the support bounding boxes as geometric prompts. SAM~3 treats such boxes as exemplars of the concept to segment, so tiling supports and query into one canvas turns them into cross-image exemplars for the query panel. The keypoints are not passed directly to the model. They appear only as markers drawn on the support panels, where they act as in-context visual cues. We project predictions from the query panel back to the original query coordinates, retain high-confidence, non-redundant masks, and compute their union. Since multiple collages are generated for each query, alternative candidates remain available when a given support combination fails. For the utility dataset, an RF-DETR~\citep{robinson2025rf} network trained on electrical assets provides query bounding boxes as a fallback.

\paragraph{Fallback logic.}
Some queries are particularly challenging, such as those containing small or partially occluded insulators. To handle these cases, CLASP supplements collage prompting with a fallback cascade. If collage prompting does not produce a valid mask, RF-DETR query boxes are combined with the text prompt to rerun SAM~3. If this stage also fails, text-only prompting is applied, followed by a multi-scale text-only pass using a lower confidence threshold. Each fallback stage is activated only when the preceding stage fails. The no-collage pathway initially uses a detector-box prompt and follows the same fallback cascade upon failure. We report nonempty-mask availability separately from mask segmentation accuracy.

\subsection{Embedding Extraction}

Once the query mask is available, we construct the input for the downstream tasks. To construct a \emph{masked crop}, we crop the image using the bounding box of the mask $M_q$ with a $10\%$ padding margin on each side, set all background pixels to zero, and resize the resulting patch to the input resolution of the backbone. For downstream classification and clustering, the masked crop is passed through a frozen backbone $f_\theta$ to obtain the embedding
\begin{equation}
\mathbf{e} = f_\theta\big(\mathrm{crop}(I_q \odot M_q)\big),
\qquad \mathbf{e} \in \mathbb{R}^d,
\end{equation}
where $\odot$ denotes pixelwise masking. For Vision Transformer backbones, the embedding is the \texttt{CLS} token of the final layer. No backbone weights are fine-tuned at any point.

All downstream comparisons are based on frozen DINOv2-L \texttt{CLS} embeddings of dimension $1024$. Inputs differ across pathways: Original uses the unmasked image, the two segmentation pathways use masked crops, and, for type grouping, an additional RF-DETR pathway uses independently generated box crops that retain the background.

\subsection{Classification}

The frozen embeddings are fed to an RBF-kernel support vector machine (SVM) trained on the labeled query set. Features are standardized within each training fold, and we use balanced class weights, $C=10$, and $\gamma=\texttt{scale}$.

The supervised classifier head learns three severity classes: good, minor defect, and major defect. The internal cross-validation evaluates defect-severity grading rather than automated maintenance decision-making, since minor defects do not necessarily require immediate field intervention but may pose a safety risk during subsequent interventions.

\section{Experimental Setup}

\subsection{Datasets and Tasks}
\label{sec:dataset}

We use a public segmentation benchmark and two task-specific subsets of utility inspection imagery. Each subset addresses a distinct evaluation question: whether CLASP can recover the insulator foreground, whether the frozen representations can group insulators by type, and whether masked inputs improve supervised severity grading. The two internal subsets partially overlap and therefore should not be considered independent datasets.

\paragraph{Public foreground segmentation: Mendeley.}
The Porcelain Disk Type Insulators dataset, version~1~\citep{jiskani2026porcelain}, contains aerial inspection images with polygon annotations. We evaluate whole-insulator segmentation using the supplied Insulator class; the defect-region annotations are not used. Three images from the training subset are selected as fixed support images and are excluded from the evaluation. The remaining 252 query images contain 386 insulator instances and comprise 203 training, 27 validation, and 22 test images from the original dataset splits. We pool the three splits for evaluation because the segmentation model remains frozen and no task-specific segmentation training or fine-tuning is performed. Section~\ref{sec:mendeley} provides further details on the prompting procedure and mask-evaluation metrics.

\paragraph{Internal type grouping: single- and double-shed insulators.}
The type subset contains 1,129 utility inspection crops: 668 single-shed and 461 double-shed pin insulators. It includes images from the good, minor, major, and other-defect folders. Images are required to have a minimum short-side length of 50 pixels. Exact duplicates are removed within each type, while byte-identical images assigned to different types are excluded from both classes. The type labels are derived from the folder names and are used only to evaluate clustering performance and visualize the resulting groups. The same images are evaluated across all four input representations. When a mask is empty or a detection is missing, the original image is used as a fallback. No type classifier is trained.

\begin{figure}[t]
\centering
\setlength{\tabcolsep}{1.2pt}
\renewcommand{\arraystretch}{1}
\begin{tabular}{@{}>{\centering\arraybackslash}m{5mm}
                  *{3}{>{\centering\arraybackslash}m{0.23\columnwidth}}@{}}
\rotatebox{90}{\small Good} &
  \includegraphics[width=0.23\columnwidth]{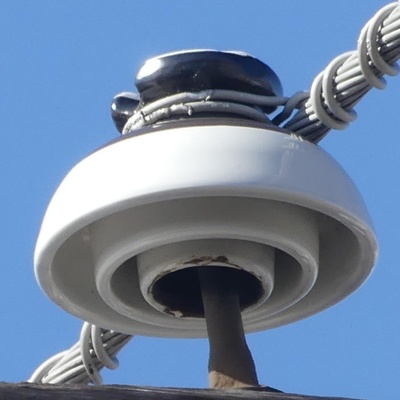} &
  \includegraphics[width=0.23\columnwidth]{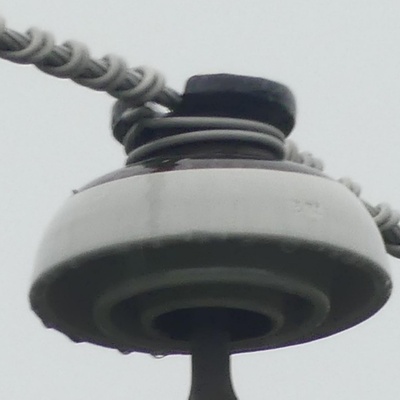} &
  \includegraphics[width=0.23\columnwidth]{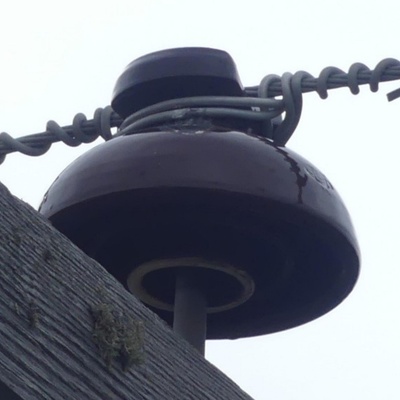} \\[1.2pt]
\rotatebox{90}{\small Minor} &
  \includegraphics[width=0.23\columnwidth]{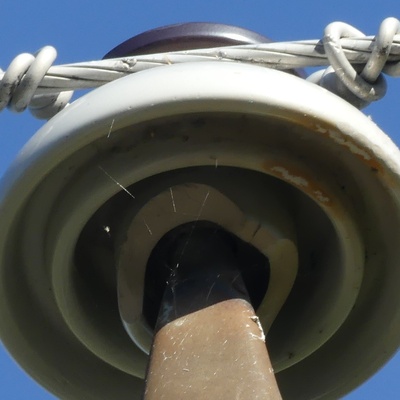} &
  \includegraphics[width=0.23\columnwidth]{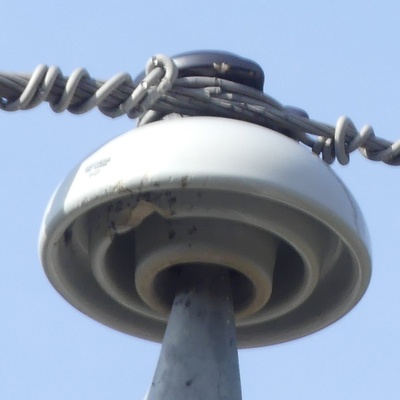} &
  \includegraphics[width=0.23\columnwidth]{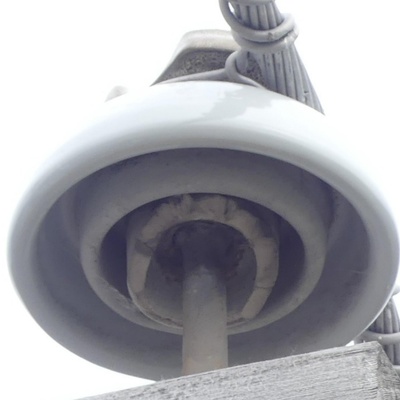} \\[1.2pt]
\rotatebox{90}{\small Major} &
  \includegraphics[width=0.23\columnwidth]{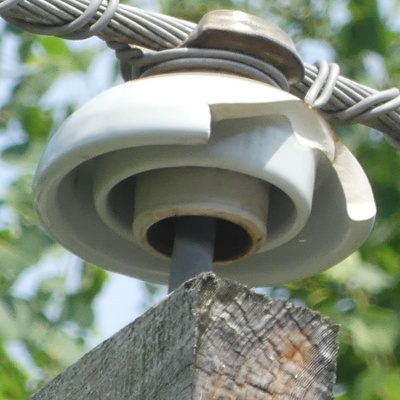} &
  \includegraphics[width=0.23\columnwidth]{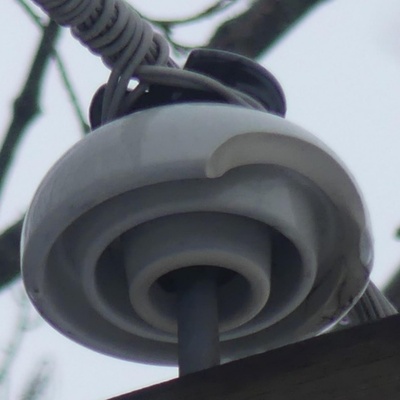} &
  \includegraphics[width=0.23\columnwidth]{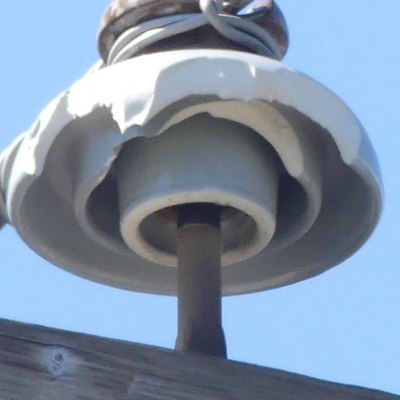} \\
\end{tabular}
\caption{Representative single-shed insulators for each severity class (three examples per row). Examples range from intact units (\emph{good}), through partial surface/cap damage (\emph{minor}), to substantial breakage of the porcelain shell (\emph{major}).}
\label{fig:dataset_examples}
\end{figure}

\paragraph{Internal severity grading: single-shed insulators.}
The severity task uses single-shed porcelain insulators. One domain expert assigned each image to one of three severity levels: \emph{good}, \emph{minor defect}, or \emph{major defect}, without access to the spatial boxes or masks. Unlike the type subset, this task excludes images from the other-defect category and uses the previously fixed comparison set of 633 query images. Table~\ref{tab:dataset} distinguishes among the raw, size-eligible, and evaluated populations, while Figure~\ref{fig:dataset_examples} illustrates the visual variability within each class.

\begin{table}[t]
\centering
\begin{tabular}{@{}lrrrr@{}}
\toprule
Population & Good & Minor & Major & Total \\
\midrule
Target roster & 313 & 245 & 103 & 661 \\
Size-eligible & 298 & 244 & 100 & 642 \\
Common valid masks & 293 & 240 & 100 & 633 \\
\bottomrule
\end{tabular}
\caption{Single-shed insulator populations. Nineteen images fail the 50-pixel short-side filter. All classifier comparisons use the fixed 633-query roster, for which both pathways produce valid masks.}
\label{tab:dataset}
\end{table}

The images exhibit substantial intra-class variability in lighting, viewing angle, distance, and background clutter. Of the 661 target images, 642 satisfy the 50-pixel short-side criterion. CLASP produces nonempty masks for all 642 of them and the no-collage pathway for 640. The evaluation uses a fixed subset of 633 queries, defined before the final inference run as the images for which both pathways produced valid masks. All backbone, classification-head, and input-representation comparisons use the same 633 query images and cross-validation folds.

Five of the fifteen support images also appear in the target query pool, and three of them are among the 633 evaluated queries (0.5\%). We keep them because, in a reusable support-bank workflow, annotated supports are themselves routine inspection images.

\subsection{Evaluation Protocol}
\label{sec:protocol}

Severity-grading comparisons use five-fold image-level cross-validation (CV), stratified by severity class. All input representations are evaluated on the same 633 query images with a single saved fold assignment (seed 42). These folds provide an internal estimate of performance and do not replace an independent held-out test set.

We report pooled out-of-fold macro-F1, accuracy, and major-defect recall, together with the mean and sample standard deviation of macro-F1 across folds. For macro-F1 differences between input representations, we compute 95\% percentile intervals from a paired bootstrap over query images, stratified by class (10,000 replicates, seed 42). These intervals reflect uncertainty conditional on the saved out-of-fold predictions. They do not account for model-selection uncertainty or for variability between image-source groups.

\paragraph{Reproducibility.}
Both segmentation pathways and all embeddings are generated for this study. We verify that image identifiers and mask dimensions are consistent across pathways and that every query in the 633-query evaluation subset is covered.

\paragraph{Classification metrics.}
Macro-F1 is the primary metric, averaging F1 across classes, and accuracy reports overall correct predictions. Classification metrics are computed only on valid masks, and mask availability is reported separately.

\subsection{Experimental Factors and Baselines}

The primary experiment compares insulator foreground segmentation with and without the support collage. The severity-grading comparison includes three input representations: Original, SAM~3 without collage, and CLASP. Type grouping adds a fourth representation: RF-DETR box crops generated independently of the segmentation pathways. All severity comparisons share the same backbone, classification head, labels, and CV folds. Original is a simpler baseline that uses the full image without segmentation. Each prompting strategy is evaluated as a complete pipeline, including its spatial annotations and inference passes. The effect of individual rendered markers is outside this study.

\subsection{Pooled Whole-Insulator Segmentation}
\label{sec:mendeley}

On the Mendeley benchmark (Section~\ref{sec:dataset}), the support boxes for the three fixed support images are derived from their Insulator-class training polygons. This reuses existing benchmark annotations, whereas utility support images are annotated directly with boxes and point cues. The three support images are excluded from the queries of both pathways, and evaluation uses the 252 pooled query images rather than a held-out test split.

Both conditions run once per query on the same $1600\times1600$ canvas, with the same pretrained SAM~3 model, text prompt, and post-processing. The query-only control leaves the three support panels empty, whereas CLASP fills them with the supports and passes their boxes. No point cues are drawn and no detector fallback is used, so this benchmark isolates the effect of support context. Query annotations are not used during inference, and evaluation starts only after both prediction pathways are complete.

The primary endpoint is foreground isolation, which matches the pipeline output, the union of predicted masks. For each query, we merge all ground-truth polygons of the target class into a mask $G$ and all saved predicted masks into a mask $P$, then compute $\mathrm{IoU}=|P\cap G|/|P\cup G|$ and $\mathrm{Dice}=2|P\cap G|/(|P|+|G|)$. Each metric is averaged over all 252 queries, and an empty prediction scores zero. This evaluates insulator pixels independently of how adjacent instances are separated, while penalizing both missing foreground and included background. Because the downstream tasks consume this union mask, foreground IoU directly measures what the pipeline delivers. Instance-level metrics, reported alongside, lead to the same conclusion.

As complementary instance-separation metrics, we report 101-point interpolated AP across IoU thresholds 0.50--0.95, AP50, AP75, the number of matched instances, and the number of false positives. Matched-mask shape metrics are computed only on instances matched at IoU 0.50. Paired image bootstraps use 2,000 replicates (seed 42) for percentile intervals of the mean foreground and AP differences. All metrics evaluate insulator regions, not pixel-level defects.

\begin{figure*}[t]
\centering
\includegraphics[width=\textwidth]{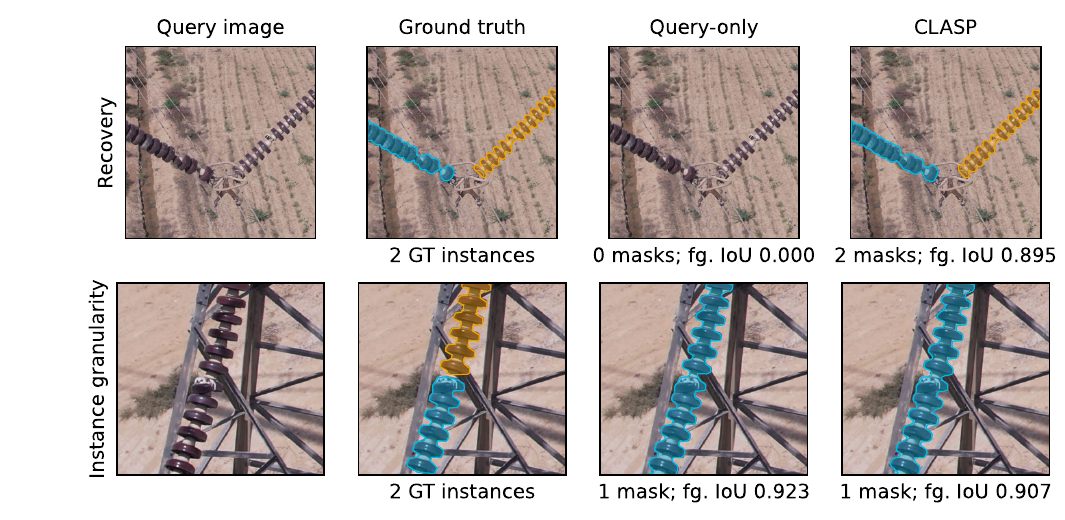}
\caption{Selected Mendeley examples illustrating recovery and instance granularity. Columns show the query image, ground-truth polygons, query-only masks, and CLASP masks. Top: CLASP recovers foreground missed by the query-only approach. Bottom: both methods merge two ground-truth instances while maintaining high foreground IoU. Union-mask metrics do not penalize instance merging when the combined foreground is correctly recovered. Prediction labels report foreground IoU, and colors distinguish individual instances within each panel. The selected cases are illustrative and are not intended to constitute a representative sample.}
\label{fig:mendeley-paired}
\end{figure*}

\subsection{Downstream Protocols and Implementation}

\paragraph{Type clustering.}
On the type subset described in Section~\ref{sec:dataset}, the utility support bank is reused without type-specific support annotation or tuning.

We apply Euclidean k-means with $k=2$ to L2-normalized embeddings, with ten initializations per fit and ten fixed seeds (42--51). Type labels are used only for evaluation and plot colors. Adjusted Rand index (ARI) is the primary clustering metric. We also report normalized mutual information (NMI) and accuracy after the best permutation of cluster identities. These are in-sample measures with the number of types specified in advance. They do not measure classification accuracy on unseen images. For visualization, we compute Uniform Manifold Approximation and Projection (UMAP) embeddings with cosine distance, 15 neighbors, and minimum distance 0.1 for seeds 42, 43, and 44. Each input representation is projected separately, without labels.

Experiments run on a GPU cluster using pretrained SAM~3 and frozen embedding backbones. Only the supervised classification head is fitted to severity labels. An RF-DETR detector that combines a general electrical-asset model and a pin-insulator-specific model provides the query boxes used in the detector-assisted steps of the utility pipeline. The no-collage pathway begins from these detector prompts, whereas CLASP uses them only as a fallback when collage prompting fails.

\section{Results}

We first assess foreground isolation, then single/double-shed type grouping and supervised severity grading. These evaluations connect the segmentation output to object-focused inspection tasks.

\subsection{Whole-Insulator Segmentation}

CLASP achieves a mean foreground IoU of $0.859$ and a Dice score of $0.911$, compared with $0.351$ and $0.366$ for query-only prompting across all 252 pooled Mendeley queries (Table~\ref{tab:mendeley}). The paired improvement in mean IoU is $0.508$ (95\% image-bootstrap interval $[0.454,0.561]$), while the corresponding improvement in Dice score is $0.545$ ($[0.487,0.600]$). These averages include empty predictions and are not conditioned on successful mask generation. Query coverage increases from 98/252 to 248/252 images.

\begin{table}[t]
\centering
\small
\setlength{\tabcolsep}{4pt}
\begin{tabular}{@{}lrr@{}}
\toprule
Metric & Query-only & CLASP \\
\midrule
Mean foreground IoU & 0.351 & 0.859 \\
Mean foreground Dice & 0.366 & 0.911 \\
Queries with mask & 98/252 & 248/252 \\
\midrule
AP@[.50:.95] & 0.186 & 0.545 \\
AP50 & 0.232 & 0.699 \\
AP75 & 0.203 & 0.621 \\
Predicted instances & 98 & 298 \\
Matched GT instances & 92/386 & 280/386 \\
Unmatched GT instances & 294 & 106 \\
False positives & 6 & 18 \\
Matched-mask mean IoU & 0.894 & 0.893 \\
Matched-mask mean Dice & 0.939 & 0.941 \\
Matched-mask boundary F1 & 0.954 & 0.967 \\
\bottomrule
\end{tabular}
\caption{Insulator segmentation on 252 pooled public queries, excluding three supports. Primary foreground IoU/Dice average per-image mask unions across all queries, including empty predictions. Complementary instance metrics match separate objects at IoU~0.50. Matched-mask shape averages describe each method's matched instances.}
\label{tab:mendeley}
\end{table}

The complementary instance analysis also favors CLASP. AP@[0.50:0.95] increases from $0.186$ to $0.545$, corresponding to a gain of $0.358$ (95\% paired interval $[0.311,0.410]$). At an IoU threshold of 0.50, the number of matched instances increases from 92 to 280 out of 386, while the number of false positives increases from 6 to 18. The mean IoU of matched masks remains approximately $0.89$ for both methods. Instance matching additionally penalizes the merging of multiple objects into a single instance, even when their combined foreground is accurately isolated. Thus, the foreground metrics distinguish this instance-granularity issue from the quality of foreground-background separation.

Figure~\ref{fig:mendeley-paired} illustrates foreground recovery and a representative instance-granularity mismatch. In the bottom example, both methods merge two ground-truth instances yet isolate their combined foreground well (IoU of $0.923$ for query-only prompting and $0.907$ for CLASP). Thus, the instance-count mismatch reflects an instance-granularity limitation rather than a foreground-segmentation failure.

\begin{figure*}[t]
\centering
\includegraphics[width=\textwidth]{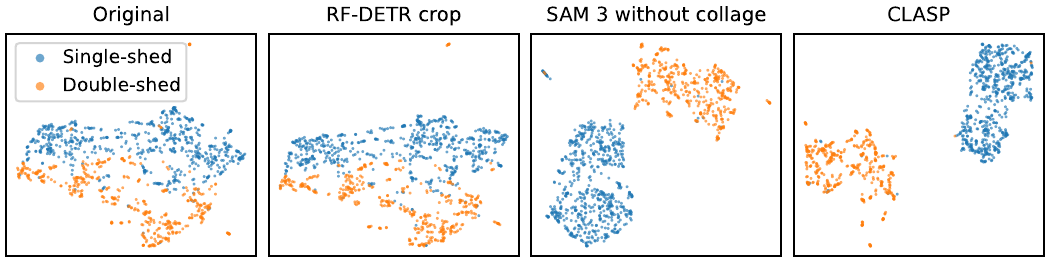}
\caption{Unsupervised UMAP projections of frozen DINOv2-L embeddings for the four input representations, generated using the predeclared UMAP seed of 42. Ground-truth labels are used only for coloring the projected points and do not influence the projection. Each panel is fitted separately, so the coordinate axes and distances across panels are not directly comparable.}
\label{fig:type-clustering}
\end{figure*}

\subsection{Unsupervised Grouping by Insulator Type}

CLASP embeddings separate single- and double-shed insulators more consistently than the other input representations (Table~\ref{tab:type-clustering}). Mean ARI increases from $0.704$ for SAM~3 without collage prompting to $0.947$ for CLASP. Original images and independent detector crops yield near-zero ARI values, indicating that their two-cluster partitions show little correspondence with the ground-truth insulator-type labels. Type information is nonetheless present locally: the fraction of the ten cosine nearest neighbors sharing a query's type is 0.905 for Original, 0.907 for detector crops, 0.960 without collage, and 0.975 for CLASP. Another factor, plausibly background context, thus dominates the main split of unmasked embeddings, whereas foreground isolation makes insulator type the dominant axis.

\begin{table}[t]
\centering
\small
\setlength{\tabcolsep}{4pt}
\begin{tabular}{@{}lrrr@{}}
\toprule
Input & ARI & NMI & Cluster acc. \\
\midrule
Original & 0.002 & 0.001 & 0.533 \\
RF-DETR crop & 0.002 & 0.001 & 0.531 \\
SAM~3 without collage & 0.704 & 0.610 & 0.913 \\
CLASP & \textbf{0.947} & \textbf{0.896} & \textbf{0.987} \\
\bottomrule
\end{tabular}
\caption{Type clustering using the same 1,129 images. Values are averaged over ten fixed k-means seeds with the number of clusters fixed at $k=2$. Accuracy is computed after permutation of the cluster identities. Ground-truth labels are used only for evaluation and are not used during clustering or representation fitting.}
\label{tab:type-clustering}
\end{table}

Clustering accuracy ranges from $0.769$ to $0.963$ across seeds for the no-collage representation, while CLASP achieves an accuracy of $0.987$ across all ten seeds. The cosine silhouette score, computed in the original embedding space, is $0.068$ for both the original images and detector crops, $0.122$ for the no-collage representation, and $0.145$ for CLASP. Two masks produced by the no-collage approach are empty, in which case the corresponding original images are retained. The UMAP projections in Figure~\ref{fig:type-clustering} illustrate differences among the representations, but the clustering metrics are computed in the original embedding space, prior to projection.

\begin{figure*}[!t]
\centering
\includegraphics[width=0.85\textwidth]{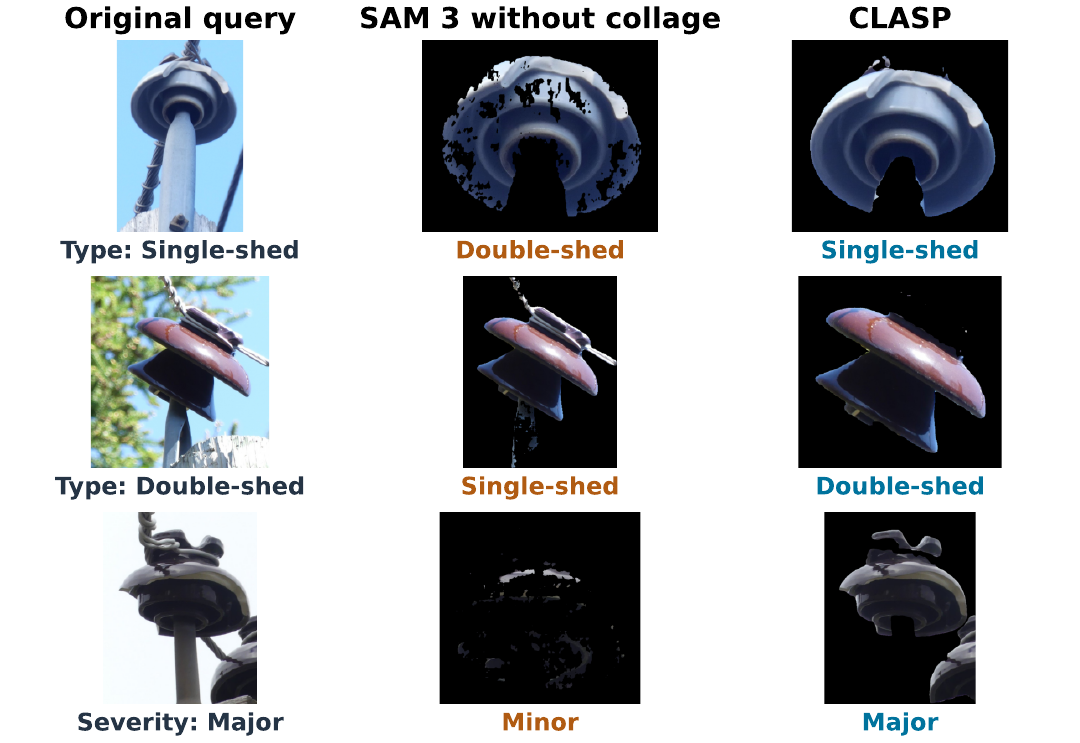}
\caption{Selected downstream corrections for internal queries. Left: original images with reference type or severity labels. Middle and right: foreground crops supplied to the frozen encoder, together with the resulting type cluster or severity prediction. Top two rows: k-means clusters after permutation matching of cluster identities to the reference type labels, using seed 42, with no supervised type classifier. Bottom row: paired out-of-fold SVM predictions for the same severity query and cross-validation folds. CLASP preserves more of the single-shed insulator surface in the first row and recovers foreground that is largely missed by the no-collage pathway in the last row. Cases are illustrative, not representative. Aggregate results are in Tables~\ref{tab:type-clustering} and~\ref{tab:classification}.}
\label{fig:downstream-examples}
\end{figure*}

\subsection{Supervised Three-Class Severity Grading}

This supervised experiment evaluates whether the masked inputs support three-class severity grading (good, minor, and major) under the same labels and cross-validation folds.

The two prompting pathways use the same SAM~3 checkpoint and text prompt, but differ in their spatial cues. The no-collage pathway uses a detector box from the query image as the spatial prompt, whereas CLASP uses support boxes within a shared canvas. Across the fixed set of 633 queries (Table~\ref{tab:classification}), CLASP improves macro-F1 from $0.806$ to $0.847$, corresponding to a gain of $+0.041$ (95\% paired image-bootstrap interval: $[+0.013, +0.070]$), and CLASP is higher in all five folds. Macro-F1 across folds shows lower variability for CLASP, at $0.847\pm0.024$, compared with $0.804\pm0.037$ for the no-collage pathway (mean $\pm$ sample standard deviation). Major-class recall increases from $0.670$ to $0.740$. Under this protocol, the full CLASP pipeline grades severity better than the no-collage pipeline. Because the two pipelines also differ in spatial prompts and inference budget, this comparison measures complete pipelines.

\begin{table}[t]
\centering
\small
\setlength{\tabcolsep}{4pt}
\begin{tabular}{@{}lrrr@{}}
\toprule
Input / pathway & Macro-F1 & Accuracy & Major recall \\
\midrule
Original & 0.831 & 0.853 & 0.700 \\
SAM~3 without collage & 0.806 & 0.820 & 0.670 \\
CLASP & \textbf{0.847} & \textbf{0.864} & \textbf{0.740} \\
\bottomrule
\end{tabular}
\caption{Three-class severity grading using the same 633 queries, labels, five cross-validation folds, frozen DINOv2-L backbone and SVM head. The original-image representation uses the full, unmasked image. Spatial prompts and inference budgets differ across methods, as described in Section~3.}
\label{tab:classification}
\end{table}

These results suggest that masking helps only when the foreground is reliably recovered: masks without collage lower macro-F1 below the Original full image, whereas CLASP masks raise it above Original on all three metrics and in four of five folds. This smaller gain ($+0.016$, 95\% paired interval $[-0.011, +0.044]$) lies within bootstrap uncertainty. Across both downstream tasks, CLASP is the only input representation that ranks first: Original is competitive for supervised grading but fails at unsupervised grouping, whereas masks without collage group types but grade severity worst.

\paragraph{Safety-relevant errors.}
CLASP reduces major-defect under-grading from 33 to 26 of the 100 major-defect queries. Among these 26 under-graded cases, 11 are misclassified as good and 15 as minor, compared with 16 and 17, respectively, for the no-collage pathway. CLASP also makes the fewest of the most critical errors, major defects graded as good: 11, compared with 16 for both Original and the no-collage pathway, and it grades no good insulator as major. The remaining errors confirm that the classifier is suited to prioritizing expert review rather than to autonomous maintenance decisions.

\paragraph{Illustrative downstream corrections.}
Figure~\ref{fig:downstream-examples} connects the foreground crops to their observed downstream outcomes. The type examples show single- and double-shed queries assigned to the correct type-matched clusters by CLASP, but not by the no-collage pathway, using the fixed clustering seed 42. The severity example shows a major defect correctly classified as major by CLASP but misclassified as minor by the no-collage pathway. These examples illustrate specific corrections observed in the saved evaluation results and are not intended to estimate their frequency.

\section{Engineering Context and Limitations}
\label{sec:deployment}

\paragraph{Power-Systems Inspection Use Case.}
CLASP provides object-focused inputs for existing inspection methods. Its frozen segmentation model and reusable support bank are independent of the supervision strategy used by the downstream task, whether supervised severity grading or unsupervised type analysis. The evaluations presented here are conducted offline. In the intended workflow, experts review the resulting visual evidence and retain final authority over maintenance decisions and updates to the enterprise asset management system (AMS).

\paragraph{Annotation Burden and Workflow Integration.}
The utility workflow replaces pixel-level support masks with a reusable bank of bounding-box and point annotations. This decouples segmentation adaptation from per-query severity labeling. The support bank guides the frozen segmenter, while severity labels are used to train the downstream classification head. The detector still requires bounding-box annotations. The benchmark boxes are derived from existing polygon annotations, and the twenty-second per-support estimate is informal. A controlled annotation-time study will quantify the total annotation cost and the reduction in expert workload.

\paragraph{Evaluation Limits.}
Backbone and classification-head selection was not performed within a nested model-selection procedure. The Mendeley evaluation pools the provided subsets and assesses segmentation of whole-insulator instances rather than individual defects. Moreover, matched-shape metrics are computed over the instances recovered by each method and may therefore describe different prediction populations.

\paragraph{Prediction-Level Uncertainty.}
The reported confidence intervals quantify uncertainty in aggregate performance, not for individual predictions. Prediction-level uncertainty estimates could help prioritize uncertain cases for expert review. Evaluating their calibration and practical value is left for future work.
\paragraph{Representation Limits.}
Type clustering uses a pre-specified cluster count and evaluates in-sample clustering structure for only two insulator types. It does not evaluate classification of unseen assets or discovery of an unknown number of asset types. The representation analysis therefore provides evidence of type-level grouping, whereas severity improvements are evaluated using a supervised classification head. Because masking and recropping are applied jointly, improved type grouping cannot be attributed solely to background suppression. Generalization beyond the two evaluated insulator types and to other asset types requires dedicated evaluation.

\section{Conclusion}

CLASP uses a reusable bank of support boxes and rendered point cues to improve foreground isolation with frozen SAM~3, without requiring task-specific support pixel masks or segmentation fine-tuning. On 252 pooled public queries, mean foreground IoU increases from $0.351$ to $0.859$. The resulting embeddings support single/double-shed type clustering, with a mean ARI of $0.947$ compared with $0.704$ without collage. For internal three-class severity grading, macro-F1 improves from $0.806$ to $0.847$ over the no-collage pathway, while major-defect recall increases from $0.670$ to $0.740$. Together, these findings demonstrate the utility of sparse-support segmentation as an object-focused front end for inspection, supporting foreground recovery, type grouping, and supervised severity grading.

\paragraph{Future Work.}
Next steps include controlled support-context ablations, grouped generalization experiments, and a prospective evaluation of expert workload. We will also extend CLASP to other assets, such as detached conductors, degraded wooden poles, and transformer surface defects, across seasonal conditions, and investigate self-supervised pretraining on unlabeled utility imagery.

\paragraph*{Acknowledgments.}
GitHub Copilot assisted with code development, debugging, and language editing. The authors reviewed its output and take full responsibility for this paper.

\bibliography{references}

\end{document}